\pdfoutput=1
\documentclass[sigconf,nonacm]{acmart}
\renewcommand\footnotetextcopyrightpermission[1]{}

\usepackage{graphicx}
\usepackage{stfloats}
\usepackage[capitalise]{cleveref}

\newlength\savewidth
\newcommand\shline{\noalign{\global\savewidth\arrayrulewidth
                            \global\arrayrulewidth 1.5pt}%
                   \hline
                   \noalign{\global\arrayrulewidth\savewidth}
                   }

\usepackage{xcolor}
\usepackage{tikz}

\usepackage{multirow}

\usepackage{enumitem}
\setlist[itemize]{leftmargin=*, topsep=.0em, itemsep=0pt, parsep=0pt, partopsep=0pt}
\setlist[enumerate]{leftmargin=*, topsep=.0em, itemsep=0pt, parsep=0pt, partopsep=0pt}

\usepackage{amsthm}
\newtheoremstyle{def_style}
  {0.5em}     %
  {0.5em}     %
  {}          %
  {}          %
  {\bfseries} %
  {.}         %
  {0.5em}     %
  {}          %

\theoremstyle{def_style}

\theoremstyle{def_style}

\usepackage{amsmath}
\usepackage{bbm}

\usepackage{mathtools}

\usepackage{balance}

\usepackage{caption}
\usepackage{subcaption}

\begin{document}

\title[Chopper: A Merchant-Level Payment Transformer]{Chopper: A Merchant-Level Payment Transformer\texorpdfstring{\\}{ }for Credit Card Fraud Detection}

\author{Claudio Salvatore Arcidiacono}
\orcid{0009-0001-6540-1644}
\affiliation{%
  \institution{Mollie}
  \country{The Netherlands}
}

\author{Ryan C. G. Chaves}
\orcid{0009-0003-5701-4737}
\affiliation{%
  \institution{Mollie}
  \country{Portugal}
}

\author{Roman Y. Enzmann}
\affiliation{%
  \institution{NVIDIA}
  \country{Germany}
}

\author{Georgios Kolovos}
\affiliation{%
  \institution{NVIDIA}
  \country{United Kingdom}
}

\renewcommand{\shortauthors}{Arcidiacono et al.}
\begin{abstract}
\sloppy
Every card payment processed by a payment service provider must be screened for fraud before it is authorized.
Many fraud patterns, such as card-testing bursts and identities reused across unrelated cardholders, only emerge from the stream of payments received by a merchant, and are difficult to capture with per-payment engineered features.
In this paper, we present Chopper, a transformer-based model that is pre-trained on merchant-level payment sequences and fine-tuned for credit card fraud detection.
Chopper alternates attention within and across payments through a small set of summary tokens per payment, and it introduces two components tailored to payment data:
1) a within-sequence rank tokenization that exposes the repetition of high-cardinality identity attributes, such as card numbers, exactly and with a vocabulary independent of their cardinality; and
2) a leakage-free sequence construction that pairs the merchant's recent payments with a fraud-enriched historical context.
On an out-of-time month of approximately 5M payments, Chopper improves over a gradient-boosted tree baseline, whose engineered features include more than 300 context features computed over the same sequences, by 105\% in PR-AUC, and by 27\% in recall and 12\% in partial ROC-AUC at 1\% false positive rate.
\end{abstract}



\maketitle

\section{Introduction}
Mollie is a European payment service provider that enables merchants, from sole
traders to large enterprises, to accept online payments through a wide range of
payment methods. Credit card payments are among the most common of these
methods, and they are also the most exposed to fraud. To protect merchants, every card
payment processed by Mollie is scored by a fraud detection model in real time.
A common approach to this task is a gradient-boosted decision
tree~\cite{ke2017lightgbm} built on engineered features~\cite{bahnsen2016feature},
extracted mostly from
the payment being scored, the merchant information and the payment history of the merchant.
Each of these features summarizes the payment history along a single,
hand-picked dimension and over a fixed time window, so a pattern that spans
multiple attributes and multiple payments is captured only if it was
anticipated when the features were designed.
For example, in a card-testing attack, a fraudster submits many low-value
payments with different stolen cards to the same merchant within a few minutes.
None of these payments is suspicious in isolation; the evidence lies in the
relation between the payment being scored and the merchant's other recent
payments.

In this paper, we present Chopper, a transformer-based
model~\cite{vaswani2017attention} that learns such patterns directly from the
sequence of payments received by a merchant, instead of from engineered
aggregates. Transformers pre-trained on financial event sequences have recently
been adopted across the industry~\cite{braithwaite2025spending,
ostroukhov2026pragma,rusakov2026foundation,yeh2025treasure,
dou2025transactiongpt,polleti2025open}, but most of them represent the history
of a single customer, account, or card, whereas the fraud patterns targeted in
this work emerge across the many cardholders that pay the same merchant.

Chopper adapts two established techniques to payment data. The first
addresses the shape of the input. As shown in \cref{fig:example}, each input
is a two-dimensional grid: up to 512 payments, each described by many
heterogeneous attributes. Flattening this grid into a single token sequence
would make attention prohibitively expensive. Instead, following tabular
foundation models such as TabPFN~\cite{hollmann2025tabpfn} and
TabICL~\cite{qu2025tabicl,qu2026tabiclv2}, which apply attention within the
rows and across the rows of a table, Chopper alternates two kinds of
attention: feature attention among the attributes of a single payment, and
time attention across payments. Time attention operates only on a small set
of summary tokens per payment, so its cost does not depend on the number of
attributes.

The second technique exploits unlabeled data: fraud labels are scarce, whereas unlabeled payment sequences are abundant. Chopper is
therefore first pre-trained with a masked objective and then fine-tuned on
the fraud labels. Masking isolated cells would make pre-training too easy,
since a hidden value can often be copied from a neighboring payment or
recomputed from other attributes of the same payment. Extending span
masking~\cite{joshi2020spanbert} to the payment grid, Chopper instead masks
rectangular patches that span consecutive payments and groups of mutually
derivable attributes.

On top of this backbone, Chopper introduces two components tailored to
merchant-level payment sequences. The first addresses identity attributes,
such as card number and email address. These attributes take millions of
distinct values, too many to learn an embedding for each, and most values
appear only a few times. What remains informative regardless of the value
itself is whether it repeats within the merchant's sequence, for example the
same email address appearing with several different cards. Chopper therefore
tokenizes each value by its frequency rank within the sequence. This
exposes exactly which values repeat and, for the most repeated ones, which
payments share a value, with a small vocabulary that does not grow with the
number of distinct values.

The second component addresses the construction of the input sequences.
During an attack, the payments immediately preceding the scored one can be
dominated by the attack itself, leaving little normal activity for
comparison. Chopper therefore pairs these recent payments with a historical
block of older, settled payments, enriched with payment known fraud outcome.
To keep training consistent with production, every fraud label and payment
outcome is shown only if it was already available at scoring time.

\begin{figure}[htp]
\centering
\footnotesize
\setlength{\tabcolsep}{4pt}
\begin{tabular}{llrlcc}
\shline
Block & Time & Amount & Card & Email & Fraud \\
\hline
\multirow{4}{*}{Historical}
 & $-94$ days & \texteuro{}129.00 & card A & email 1 & Yes \\
 & $-71$ days & \texteuro{}54.90 & card B & email 2 & No \\
 & $-66$ days & \texteuro{}19.99 & card C & email 3 & No \\
 & \multicolumn{1}{c}{$\vdots$} & \multicolumn{1}{c}{$\vdots$} & \multicolumn{1}{c}{$\vdots$} & $\vdots$ & $\vdots$ \\
\hline
\multirow{6}{*}{Recent}
 & $-41$ min & \texteuro{}54.90 & card D & email 4 & -- \\
 & $-6$ min & \texteuro{}2.00 & card E & email 5 & -- \\
 & $-4$ min & \texteuro{}2.00 & card F & email 6 & -- \\
 & $-3$ min & \texteuro{}2.00 & card G & email 7 & -- \\
 & $-1$ min & \texteuro{}2.00 & card A & email 8 & -- \\
 & \textbf{0} & \textbf{\texteuro{}2.00} & \textbf{card H} & \textbf{email 9} & \textbf{--}\rlap{\quad$\leftarrow$ scored} \\
\shline
\end{tabular}
\caption{
Example of a merchant-level payment sequence, ordered chronologically and ending with the payment being scored.
The historical block holds older payments with settled outcomes, enriched with the merchant's known frauds; the recent block holds the payments immediately preceding the scored one, whose outcomes are mostly unknown (--).
The recent block shows a card-testing pattern: the same low amount paid with a different card every few minutes, one of which (card A) was involved in a confirmed fraud.
Values are illustrative, and only a subset of the attributes is shown.
}
\Description{A table of payments from one merchant, split into a historical block with known fraud labels and a recent block ending with the scored payment, showing repeated low-value payments with different cards.}
\label{fig:example}
\end{figure}

We evaluate Chopper on an out-of-time month of approximately 5M card payments,
against a gradient-boosted tree baseline trained on the same data sources.
So that a gain cannot stem from the longer context alone, the baseline observes
the same payment sequences as Chopper through more than 300 engineered context
features. Averaged over five random seeds, Chopper improves over this baseline
by 105\% in PR-AUC, and by 27\% in recall and 12\% in partial ROC-AUC at 1\%
false positive rate.

Our key contributions are as follows:
\begin{itemize}
    \item A within-sequence rank tokenization for high-cardinality identity
    attributes, which exposes which values repeat, with a vocabulary
    independent of cardinality.
    \item A leakage-free sequence construction that places the merchant's
    fraud history in context, by pairing its recent payments with a
    fraud-enriched historical block.
    \item An evaluation showing that Chopper outperforms a gradient-boosted
    tree baseline whose engineered features aggregate the same payment
    sequences.
\end{itemize}
\section{Related Work}
\label{sec:related_work}
Foundation models, defined as models trained on broad data at scale that can be
adapted to a wide range of downstream tasks, have
become a cornerstone of modern AI research~\cite{bommasani2021opportunities}.
While large language models (LLMs) are the most prominent
examples~\cite{brown2020language}, the paradigm has been extended to other data
modalities, including tabular data, where models trained on large collections
of synthetic tables solve new prediction tasks without task-specific
training~\cite{hollmann2025tabpfn,qu2025tabicl,qu2026tabiclv2}, and financial event
sequences~\cite{braithwaite2025spending,ostroukhov2026pragma,
rusakov2026foundation,yeh2025treasure,dou2025transactiongpt,polleti2025open,
kawawabeaudan2026tradefm}, where pre-trained representations are increasingly
complementing or replacing manual feature engineering in industrial
applications~\cite{braithwaite2025spending,rusakov2026foundation,polleti2025open}.
Our work, Chopper, sits at the intersection of these two lines of research: it
borrows parts of its architecture from tabular foundation models and applies it to
sequences of payments.

Tabular foundation models such as TabPFN~\cite{hollmann2025tabpfn} and
TabICL~\cite{qu2025tabicl,qu2026tabiclv2} are trained on millions of synthetically generated
tables and solve new tasks through in-context learning, by attending over the labeled rows of a
table when predicting an unlabeled one.
To handle the two-dimensional structure of a table, TabPFN alternates attention
across the columns of a row and across the rows of a
column~\cite{hollmann2025tabpfn}, whereas TabICL and TabPFN-3 first compress each
row into a few learned summary tokens and only then let the rows
interact~\cite{qu2025tabicl,qu2026tabiclv2,grinsztajn2026tabpfn3}.
Chopper adopts both ideas, and its setting bears a close resemblance to
in-context learning: the payments of a merchant play the role of the rows of a
table, and the historical payments with a known fraud outcome play the role of
the labeled rows.
Unlike most tabular foundation models, however, which are pre-trained on synthetic
tables and draw all task-specific knowledge from the context, Chopper is
trained on real payment sequences and fraud labels from many merchants.
It therefore combines two sources of information: fraud patterns that
generalize across merchants, learned in its weights during training, and the
merchant's own context, such as its typical payments and past frauds, provided
in the input at scoring time.
Moreover, tabular foundation models treat rows as an unordered set of
independent samples, so they do not model the temporal order of the rows, nor
the irregular intervals at which payments arrive, both of which are central to
fraud detection.
Consequently, Chopper orders the rows in time and positions time attention by
the time elapsed before the scored payment, on a logarithmic scale.
In its use of past labels, Chopper is closer to KumoRFM~\cite{hudovernik2026kumorfm},
a foundation model for relational data that, at prediction time, places in
context labels computed from the past of the database, including lagged labels
of the entity being predicted.
Since Chopper predicts the label of a payment, however, the past labels in its
context belong to other payments of the same merchant rather than to the
entity being predicted.

A large body of work models transaction data as sequences of events.
Early approaches relied on recurrent networks, trained either with contrastive
objectives that pull together representations of subsequences from the same
customer~\cite{babaev2022coles} or with generative objectives that predict the
next transaction~\cite{skalski2023towards}.
Hierarchical transformers for sequential tabular data then encoded the fields
of each transaction before the sequence of
transactions~\cite{padhi2021tabular,zhang2023fata}, and recent industrial
foundation models pre-train on up to billions of events:
nuFormer~\cite{braithwaite2025spending} predicts credit default from customer
transaction histories, PRAGMA~\cite{ostroukhov2026pragma} and the model
of~\cite{rusakov2026foundation} combine transactions and other customer events
in one sequence, TREASURE~\cite{yeh2025treasure} and
TransactionGPT~\cite{dou2025transactiongpt} model the transactions of
cardholders in a payment network, and~\cite{polleti2025open} learns
representations from short open banking histories.
Most of them keep the hierarchical design, encoding each event before the
sequence~\cite{ostroukhov2026pragma,rusakov2026foundation,yeh2025treasure,
dou2025transactiongpt}, while others flatten the history into a single
sequence of tokens~\cite{braithwaite2025spending,polleti2025open}.
Concurrently with our work, the Large Payments Model~\cite{raman2026large},
trained on card payments of an acquirer, interleaves two block types like
Chopper: it compresses each transaction into a few latent channels and
alternates attention among the channels of a transaction with causal attention
through time within each channel.
Most are pre-trained autoregressively, by predicting the next
event or token~\cite{yeh2025treasure,dou2025transactiongpt,
braithwaite2025spending,rusakov2026foundation}, while others reconstruct masked
parts of the history~\cite{ostroukhov2026pragma,polleti2025open}.
Chopper belongs to the latter family, but unlike PRAGMA, which masks individual
tokens, single events, and keys, it masks patches that span several payments
and attributes. In payment data, an individual value can often be
recovered without modeling the sequence: many attributes, such as the currency
or the card issuing country, barely change across a merchant's sequence and
can be copied from a neighboring payment, while others are derived from one
another, such as the email provider from the email domain, and can be
recomputed from the same payment. Masking whole patches removes these
shortcuts.

Despite their differences, most of these models share a key characteristic: each
sequence represents the history of the customer side of a transaction, typically
a customer, an account, or a card.
Chopper also models the history of a single entity, but from the receiving
side: the sequence of payments received by a merchant, which interleaves the
payments of many independent cardholders.
This perspective is what exposes attacks that span multiple cards, such as card
testing, but it also changes the role of high-cardinality attributes: rather
than predicting their values, Chopper
encodes whether they repeat across the payments of the sequence.
The split of a merchant's sequence into a recent and a historical block also
echoes industrial recommender systems, which combine a real-time model of a
user's latest actions with a long-term representation of their
behavior~\cite{pancha2022pinnerformer,xia2023transact}.
In Chopper, however, both horizons are read by the same model, and the
historical one additionally serves as a reference of usual behavior that an
ongoing attack cannot overwrite.

The idea of encoding identifiers by their repetitions rather than by their
values has a precedent in deep learning for source code, where the
out-of-vocabulary identifiers of a code snippet are replaced with placeholders
numbered in order of first appearance or, in an equally effective variant, of
frequency~\cite{chirkova2021simple}.
Concurrently with and independently of our work, ID2Pattern~\cite{zhao2026id2pattern}
applies a closely related encoding to identity attributes of payments: it
replaces each identity value with its order of first appearance in the user's
own sequence of transactions, together with occurrence and recurrence
statistics, and abstracts these encodings into discrete patterns with a
pre-trained codebook.
Chopper instead ranks identity values by their frequency in a merchant's
sequence, across the payments of many cardholders, and computes the ranks over
both the recent and the historical block, so that an identity can be linked to
past confirmed frauds.
That the two works arrived at such encodings independently suggests that they
are a natural fit for high-cardinality payment identifiers.
\section{Methodology}
This section details the proposed Chopper model.
We begin by formalizing the problem and the construction of the input sequences in \cref{sec:problem}.
Next, we describe how payments are converted into tokens in \cref{sec:tokenization}, including the rank tokenization of high-cardinality identity attributes.
Subsequently, we present the model architecture in \cref{sec:architecture}.
Finally, we describe the two training stages, i.e., masked pre-training in \cref{sec:pretraining} and fine-tuning for fraud detection in \cref{sec:finetuning}.

\subsection{Problem Formulation}
\label{sec:problem}
Each data sample is built around a single card payment to be scored, which we call the \textit{scored payment}, and it comprises the sequence of payments received by the same merchant up to and including the scored payment.
Formally, a sample consists of a sequence $S = (x_1, \dots, x_T)$ of $T \leq L$ payments in chronological order, where $x_T$ is the scored payment and $L$ is the maximum sequence length, together with a vector of merchant attributes $z = (z_1, \dots, z_M)$ and a binary target $y \in \{0, 1\}$ indicating whether the scored payment is fraudulent.
Each payment $x_t = (a_{t,1}, \dots, a_{t,A})$ is described by $A$ attributes, and a scalar, $\delta_t \geq 0$, denoting the time in seconds between payment $t$ and the scored payment.
The merchant attributes are constant across the sequence and are therefore stored once per sample rather than once per payment.
The task is to estimate $P(y = 1 \mid S, z)$ at the moment the scored payment is created.

The sequence consists of two blocks, as illustrated in \cref{fig:example}.
The \textit{recent} block contains the last $L_r$ payments of the merchant, regardless of whether they were paid.
The \textit{historical} block contains up to $L_h = L - L_r$ older payments, restricted to paid payments that were created more than 60 days before the start of the month of the scored payment and paid before it.
In our experiments, $L = 512$ and the sequence is split evenly, i.e., $L_r = L_h = 256$.
Since fraud is rare, up to half of the historical block is filled with the most recent payments of the merchant whose fraud report was available at the start of the month, and the remaining slots are filled with its most recent other payments.
\cref{sec:ablation} shows that replacing this historical block with as many additional recent payments degrades performance.
The historical block is shared by all scored payments of a merchant within the same calendar month, which makes its construction affordable at the scale of our data.
Payments that fall within the recent block are excluded from the historical block, so the two blocks never overlap.
When a merchant has less than $L$ payments, the sequence is simply shorter.

\subsection{Tokenization}
\label{sec:tokenization}
Chopper converts every payment attribute value into a token of the form \texttt{attribute=value} from a single, flat vocabulary, so that a payment is a row of $A$ integer tokens and a sequence is a two-dimensional grid of tokens.
A single embedding table is thus shared by all attributes.
Attributes are tokenized according to their type.
For categorical attributes, a value receives its own token if it accounts for at least 0.01\% of the non-missing values of its attribute; rarer values are mapped to a shared unknown token, which the attribute embedding of \cref{eq:embedding} distinguishes across attributes.
Numerical attributes, such as the amount, are discretized into 100 quantile buckets, and each bucket becomes a token.
Two kinds of numerical attributes use hand-picked bucket edges instead: attributes with few distinct values and the time between a payment and the scored payment, which is discretized on a logarithmic scale.
Hence, every attribute reaches the model as a token; the only continuous input is the elapsed time $\delta_t$, which sets the positions of the payments in the time layers (\cref{sec:architecture}).
Missing values are not treated as a special case: each attribute has its own missing-value token.
The vocabulary and the quantile boundaries are learned from the training period only.

\paragraph{Rank tokenization}
Identity attributes, such as the cardholder name and the card number, identify who is paying and how, and they are impractical to tokenize with a vocabulary: they take millions of distinct values, most of which are too rare to learn an embedding for, and new values keep appearing after training.
Before ranking, text values are normalized for case, accents, and punctuation, so that trivially different spellings of the same value are treated as equal.
For an identity attribute $a$ and a value $v$, let $c_a(v) = |\{t : x_{t,a} = v\}|$ be the number of payments in the sequence that carry $v$.
Values with $c_a(v) = 1$ are mapped to the token \texttt{a=unique}.
The remaining, repeated values are sorted by decreasing $c_a(v)$, with ties broken in favor of the most recent occurrence, and the value at position $r$ is mapped to the token \texttt{a=rank}$r$.
Ranks beyond a cap $R$ are merged into \texttt{a=rank}$R$, and missing values are mapped to \texttt{a=NULL}.
\cref{fig:rank} shows an example.

\begin{figure}[htp]
\centering
\footnotesize
\setlength{\tabcolsep}{4pt}
\begin{tabular}{lllll}
\shline
Time & Cardholder name & Name token & Card & Card token \\
\hline
$-94$ days & Marie Curie & \texttt{unique} & card A & \texttt{rank1} \\
$-71$ days & Isaac Newton & \texttt{rank2} & card B & \texttt{unique} \\
$-66$ days & Niels Bohr & \texttt{unique} & card C & \texttt{unique} \\
\hline
$-41$ min & Isaac Newton & \texttt{rank2} & card D & \texttt{unique} \\
$-6$ min & Albert Einstein & \texttt{rank1} & card E & \texttt{unique} \\
$-4$ min & Albert Einstein & \texttt{rank1} & card F & \texttt{unique} \\
$-3$ min & Albert Einstein & \texttt{rank1} & card G & \texttt{unique} \\
$-1$ min & Albert Einstein & \texttt{rank1} & card A & \texttt{rank1} \\
\textbf{0 (scored)} & \textbf{Albert Einstein} & \textbf{\texttt{rank1}} & \textbf{card H} & \textbf{\texttt{unique}} \\
\shline
\end{tabular}
\caption{
Rank tokenization of two identity attributes for the sequence in \cref{fig:example}, with illustrative cardholder names, assuming that the payments shown form the whole sequence.
Values that occur once are mapped to \texttt{unique}; repeated values are ranked by their number of occurrences within the sequence, so the name used five times becomes \texttt{rank1} and the one used twice becomes \texttt{rank2}.
Card A carries the same token in the historical and in the recent block.
}
\Description{A table listing, for each payment of the example sequence, the cardholder name and the card together with their rank tokens: unique, rank1, or rank2.}
\label{fig:rank}
\end{figure}

This tokenization has three properties.
First, it is explicit: value equality is resolved before the first layer of the model rather than left for the model to discover.
Values are compared through 64-bit hashes, whose probability of a collision is below $10^{-14}$ per attribute and sequence.
The tokens therefore tell the model which values repeat and, for each of the $R - 1$ most repeated values, which payments share it.
Beyond them, the merge into \texttt{rank}$R$ keeps only the fact that a value repeats, not which other payments share it.
Second, it is compact and consistent: each identity attribute needs only $R + 2$ tokens regardless of its cardinality, and \texttt{rank1} denotes the most repeated value in every sequence, so its embedding is trained on consistent semantics.
Third, ranks are computed over the whole sequence rather than per block, so an identity that appears in the historical block, e.g., on a confirmed fraud, and again in the recent block carries the same token in both places, which, for identities within the cap, gives the model a shared key to relate the two.
Singletons deliberately share a single \texttt{unique} token rather than being ranked by recency, since recency is already encoded by the time attributes, and ranking them would give \texttt{rank1} a different meaning in sequences without repetitions.
\cref{tab:ablation_tokenization} compares rank tokenization with hashing identity values into learned embeddings.

\paragraph{Merchant attributes}
The merchant attributes $z$ are tokenized with the same vocabulary.
Storing them as columns of the grid would repeat an identical value at every payment and increase the cost of feature attention for no additional information; they are instead combined into a single merchant vector, as described in the next subsection.

\subsection{Model Architecture}
\label{sec:architecture}
The overall architecture of Chopper is illustrated in \cref{fig:overall}.
It builds on the design of tabular foundation models~\cite{hollmann2025tabpfn,qu2026tabiclv2}, in which attention within a row models the interactions among the attributes of a sample and attention across rows models the interactions among samples; here, the samples are payments.

\begin{figure}[htp]
\centering
\begin{tikzpicture}[
    cell/.style={draw, minimum width=0.5cm, minimum height=0.42cm, inner sep=0pt, font=\scriptsize},
    sum/.style={cell, fill=orange!35},
    att/.style={cell, fill=blue!10, minimum width=0.62cm},
    msk/.style={cell, fill=gray!45, minimum width=0.62cm, font=\tiny\ttfamily},
    dots/.style={minimum width=0.5cm, minimum height=0.42cm, inner sep=0pt, font=\scriptsize},
    lbl/.style={font=\scriptsize},
    head/.style={draw, rounded corners=2pt, fill=green!12, font=\scriptsize, align=center, inner sep=3pt},
    >=latex
]
\foreach \r/\y/\name in {1/0/1, 2/-0.6/2, 4/-1.8/T} {
    \node[sum] (s1\r) at (0,\y) {$s_1$};
    \node[dots] (sd\r) at (0.5,\y) {$\cdots$};
    \node[sum] (sK\r) at (1.0,\y) {$s_K$};
    \node[att] (c1\r) at (1.85,\y) {$a_{\name,1}$};
    \node[att] (c2\r) at (2.55,\y) {$a_{\name,2}$};
    \node[dots] (cd\r) at (3.25,\y) {$\cdots$};
    \node[att] (cA\r) at (3.95,\y) {$a_{\name,A}$};
    \node[lbl, anchor=east] at (-0.35,\y) {payment $\name$};
}
\node[msk] at (2.55,-0.6) {[MASK]};
\foreach \x in {0,1.0,1.85,2.55,3.95} {\node[dots] at (\x,-1.2) {$\vdots$};}

\draw[orange!90!black, thick, rounded corners=3pt] (-0.3,0.3) rectangle (1.3,-2.1);
\node[lbl, orange!80!black, anchor=south] at (0.5,0.3) {Summary tokens};

\draw[blue!70, thick, rounded corners=3pt] (1.45,0.3) rectangle (4.35,-2.1);
\node[lbl, blue!70!black, anchor=south] at (2.9,0.3) {Payment attributes};

\node[head] (cls) at (0.5,-3.55) {concatenate $\rightarrow$ linear\\fraud score $\hat{y}$};
\node[head] (mlm) at (3.05,-3.55) {MLM head\\predicts \texttt{[MASK]}};
\draw[green!50!black, very thick, rounded corners=2pt] (-0.24,-1.57) rectangle (1.24,-2.03);
\draw[->, very thick, green!50!black] (0.5,-2.03) -- (cls.north);
\node[draw, circle, inner sep=0pt, minimum size=0.34cm, font=\scriptsize, fill=white] (plus) at (3.05,-2.7) {$+$};
\node[cell, fill=violet!20, minimum width=0.62cm] (merch) at (4.15,-2.7) {$\mathbf{m}$};
\node[lbl, anchor=west] at (merch.east) {merchant};
\draw[gray!70!black, thick, dashed, rounded corners=2pt] (-0.24,-0.39) rectangle (1.24,-0.81);
\draw[->, thick, gray!70!black, rounded corners=3pt] (2.86,-0.6) -- (3.05,-0.6) -- (plus.north);
\draw[->, thick, gray!70!black, rounded corners=3pt] (1.24,-0.6) -- (1.375,-0.6) -- (1.375,-2.7) -- (plus.west);
\draw[->, thick, gray!70!black] (merch.west) -- (plus.east);
\draw[->, thick, gray!70!black] (plus.south) -- (mlm.north);
\node[font=\tiny, anchor=west, inner sep=1.5pt] at (3.05,-2.3) {$\mathbf{W}_c$};
\node[font=\tiny, anchor=south, inner sep=1.5pt] at (2.1,-2.7) {$\mathbf{W}_u$};
\node[font=\tiny, anchor=south, inner sep=1.5pt] at (3.53,-2.7) {$\mathbf{W}_m$};
\node[lbl, anchor=north] at (cls.south) {fine-tuning};
\node[lbl, anchor=north] at (mlm.south) {pre-training};
\end{tikzpicture}
\caption{
The overall architecture of Chopper.
Each payment is a row of $K$ learned summary tokens (orange) followed by $A$ attribute tokens (blue), embedded as in \cref{eq:embedding}.
Feature layers attend over the tokens of one payment, and time layers attend over the summary tokens across payments, positioned by the elapsed time between them.
During pre-training, each masked cell (\texttt{[MASK]}) is predicted from its final representation, the summary tokens of its payment (dashed box), and the merchant vector $\mathbf{m}$, projected by $\mathbf{W}_c$, $\mathbf{W}_u$, and $\mathbf{W}_m$, respectively, and summed (\cref{sec:pretraining}); during fine-tuning, only the summary tokens of the scored payment $T$ (green box) are concatenated and mapped to a fraud score.
}
\Description{A grid of payments by tokens, with one box around the summary token columns and one around the attribute token columns, feeding a classification head and a masked prediction head.}
\label{fig:overall}
\end{figure}
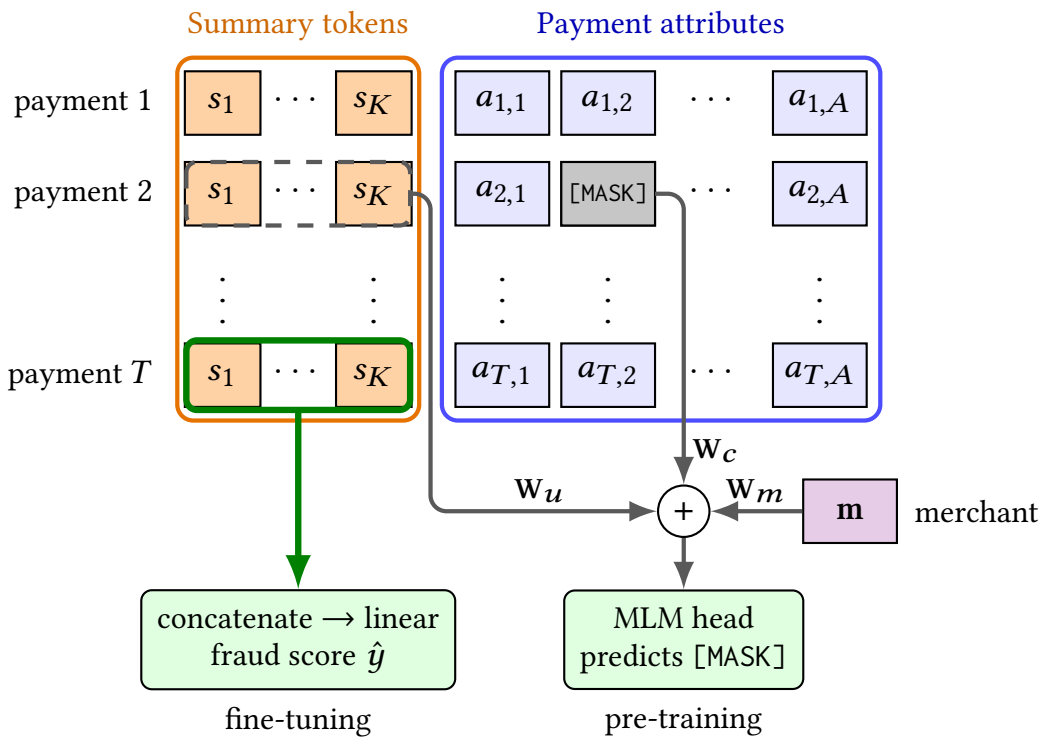
\begin{figure*}[t]
\centering
\begin{tikzpicture}[
    cell/.style={draw, minimum width=0.5cm, minimum height=0.42cm, inner sep=0pt, font=\scriptsize},
    att/.style={cell, fill=blue!10},
    sum/.style={cell, fill=orange!35},
    msk/.style={cell, fill=gray!45, font=\tiny\ttfamily},
    faded/.style={draw=gray!35, fill=gray!6, text=gray!50},
    lbl/.style={font=\scriptsize},
    title/.style={font=\small, anchor=south},
    stepnum/.style={circle, draw, fill=white, inner sep=0.6pt, font=\tiny},
    fa/.style={->, >=latex, thick, blue!70!black},
    ta/.style={->, >=latex, thick, orange!85!black},
    both/.style={<->},
    pics/grid/.style={code={
        \foreach \t in {1,2,3} {
            \foreach \a/\x in {1/1.55,2/2.15,3/2.75} {
                \node[att, faded] (-x\t\a) at (\x,{-(\t-1)*0.8}) {$a_{\t,\a}$};
            }
            \foreach \k/\x in {1/0,2/0.6} {
                \node[sum, faded] (-s\t\k) at (\x,{-(\t-1)*0.8}) {$s_{\k}$};
            }
        }
    }},
]
\pic (A) at (0,0) {grid};
\foreach \t in {1,2,3} {\node[lbl, anchor=east] at (-0.4,{-(\t-1)*0.8}) {payment \t};}
\foreach \a in {1,2,3} {\node[att] at (A-x2\a) {$a_{2,\a}$};}
\foreach \k in {1,2} {\node[sum] at (A-s2\k) {$s_{\k}$};}
\foreach \src/\h in {A-x23/0.56, A-x22/0.48, A-x21/0.4, A-s22/0.34} {
    \draw[fa, both] ([xshift=1pt]\src.north) .. controls +(0,\h) and +(0,\h) .. (A-s21.north);
}
\draw[fa, both] ([xshift=2pt]A-x21.south) .. controls +(0,-0.34) and +(0,-0.34) .. ([xshift=-2pt]A-x22.south);
\draw[fa, both] ([xshift=2pt]A-x22.south) .. controls +(0,-0.34) and +(0,-0.34) .. ([xshift=-2pt]A-x23.south);
\draw[fa, both] ([xshift=-3pt]A-x21.south) .. controls +(0,-0.5) and +(0,-0.5) .. ([xshift=3pt]A-x23.south);
\node[title] at (1.25,0.6) {(a) Feature layer};

\begin{scope}[xshift=4.6cm]
\pic (B) at (0,0) {grid};
\foreach \t in {1,2,3} {
    \node[sum] at (B-s\t1) {$s_1$};
    \node[sum] at (B-s\t2) {$s_2$};
}
\draw[ta, both] ([yshift=-2pt]B-s11.west) .. controls +(-0.32,0) and +(-0.32,0) .. ([yshift=2pt]B-s21.west);
\draw[ta, both] ([yshift=2pt]B-s31.west) .. controls +(-0.32,0) and +(-0.32,0) .. ([yshift=-2pt]B-s21.west);
\draw[ta, both] ([yshift=-2pt]B-s12.east) .. controls +(0.32,0) and +(0.32,0) .. ([yshift=2pt]B-s22.east);
\draw[ta, both] ([yshift=2pt]B-s32.east) .. controls +(0.32,0) and +(0.32,0) .. ([yshift=-2pt]B-s22.east);
\draw[ta, both] ([yshift=2pt]B-s11.west) .. controls +(-0.46,0) and +(-0.46,0) .. ([yshift=-2pt]B-s31.west);
\draw[ta, both] ([yshift=2pt]B-s12.east) .. controls +(0.46,0) and +(0.46,0) .. ([yshift=-2pt]B-s32.east);
\node[lbl, orange!80!black, align=center, anchor=north] at (0.8,-2.0) {one stream per summary token,\\positioned by elapsed time};
\node[title] at (1.25,0.6) {(b) Time layer};
\end{scope}

\begin{scope}[xshift=9.2cm]
\pic (C) at (0,0) {grid};
\node[att] at (C-x12) {$a_{1,2}$};
\node[sum] at (C-s11) {$s_1$};
\node[sum] at (C-s21) {$s_1$};
\node[msk] at (C-x22) {[MASK]};
\draw[fa] (C-x12.north) .. controls +(-0.3,0.4) and +(0.3,0.4) .. node[stepnum, pos=0.5] {1} (C-s11.north);
\draw[ta] (C-s11.west) .. controls +(-0.4,0) and +(-0.4,0) .. node[stepnum, pos=0.5, xshift=-3pt] {2} (C-s21.west);
\draw[fa] (C-s21.south) .. controls +(0.3,-0.4) and +(-0.3,-0.4) .. node[stepnum, pos=0.5] {3} (C-x22.south);
\node[title] at (1.25,0.6) {(c) Reconstructing a masked cell};
\end{scope}
\end{tikzpicture}
\caption{
Attention flow in Chopper, illustrated with three payments, three attributes, and $K = 2$ summary tokens.
Arrows show the direction in which information flows, from the attended tokens to the attending one; double-headed arrows indicate that the two tokens attend to each other, since attention within each layer is full, bidirectional self-attention. Tokens that do not take part are grayed out.
(a) In a feature layer, every token of a payment attends to all tokens of the same payment: the summary tokens gather information from the attributes (arrows above the row), and the attributes attend to each other (arrows below the row); for clarity, only the arrows involving $s_1$ and those among the attributes are drawn.
(b) In a time layer, only the summary tokens attend across payments, and token $s_k$ of one payment attends only to token $s_k$ of the other payments, positioned by the elapsed time between them; all pairs of payments are connected.
(c) Since attribute tokens of different payments never attend to each other, the evidence needed to reconstruct a masked cell from another payment travels through the summary tokens: it is written into a summary token by a feature layer (1), carried across payments by a time layer (2), and read back by the next feature layer (3).
}
\Description{Three small grids of payments by tokens. The first shows arrows among the tokens of one payment; the second shows arrows between the same summary token of different payments; the third shows a three-step path from an attribute of payment 1 to a masked attribute of payment 2 through their summary tokens.}
\label{fig:attention}
\end{figure*}
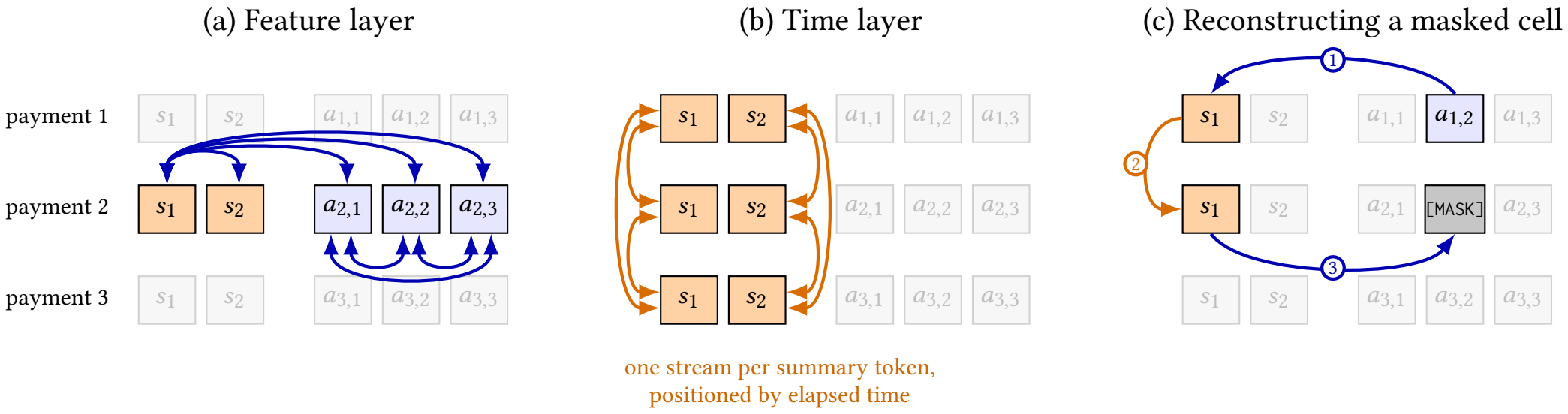

\paragraph{Embedding}
Let $\mathbf{E} \in \mathbb{R}^{|V| \times d}$ be the token embedding matrix, where $|V|$ is the vocabulary size and $d$ the hidden dimension.
The merchant vector is the sum of the embeddings of the merchant attributes, $\mathbf{m} = \sum_{j=1}^{M} \mathbf{E}[z_j]$, which keeps the number of merchant attributes out of the shape of the model.
Each cell of the grid is embedded as
\begin{equation}
\label{eq:embedding}
    \mathbf{e}_{t,a} = \mathrm{LN}\left(\mathbf{E}[a_{t,a}] + \mathbf{p}_a + \mathbf{m}\right),
\end{equation}
\noindent where $\mathbf{p}_a \in \mathbb{R}^d$ is a learned embedding of attribute $a$ that gives the feature layers an explicit notion of which attribute a cell belongs to, and $\mathrm{LN}$ denotes layer normalization.
Adding $\mathbf{m}$ to every cell conditions the whole representation on the merchant, so that the model can learn what constitutes usual behavior for each merchant.

\paragraph{Summary tokens}
Following TabICL~\cite{qu2025tabicl,qu2026tabiclv2}, which prepends four learned [CLS] tokens to each row, each payment is extended with $K$ learned summary tokens $\mathbf{s}_1, \dots, \mathbf{s}_K \in \mathbb{R}^d$, shared by all payments.
The input of the first layer for payment $t$ is the sequence of $K + A$ vectors
\begin{equation}
    \mathbf{H}^{(0)}_t = \left[\mathbf{s}_1 + \mathbf{m}, \dots, \mathbf{s}_K + \mathbf{m}, \mathbf{e}_{t,1}, \dots, \mathbf{e}_{t,A}\right].
\end{equation}
\noindent The summary tokens are the only tokens that exchange information across payments, and they are read by both output heads: the fraud detection head reads only the summary tokens (\cref{sec:finetuning}), while the masked prediction head reads them together with the masked cell (\cref{sec:pretraining}).

\paragraph{Alternating layers}
The encoder is a stack of $N$ pre-norm Transformer blocks~\cite{vaswani2017attention,xiong2020layer} with SwiGLU feed-forward networks~\cite{shazeer2020glu}, alternating between two types that differ only in the set of tokens over which attention is computed.
The flow of attention in the two types of layers is illustrated in \cref{fig:attention}.
A \textit{feature layer} applies self-attention to the $K + A$ tokens of each payment independently, so the summary tokens of a payment gather information from its attributes, and attributes interact with each other.
A \textit{time layer} applies self-attention to the summary tokens only, across payments: for each $k \in \{1, \dots, K\}$, the sequence $(\mathbf{h}_{1,k}, \dots, \mathbf{h}_{T,k})$ is processed independently, with weights shared across the $K$ streams, so the $K$ streams exchange information only through the feature layers.
The stack starts with a feature layer and ends with a time layer.
Only this last time layer acts as a readout, since no feature layer follows it: it lets the summary tokens of each payment gather information from the whole sequence one last time before they are read by the output heads, while the attribute tokens keep their representation from the last feature layer.

\paragraph{Time-aware positions}
Payments arrive at highly irregular intervals, so the index of a payment in the sequence is a poor measure of its position in time.
Time layers use rotary position embeddings~\cite{su2024roformer} with a continuous position derived from the elapsed time, $\pi_t = -\phi(\delta_t)$, where
\begin{equation}
    \phi(\delta) = 8 \ln\left(1 + \delta / 8\right)
\end{equation}
\noindent is a soft logarithmic transform, with $\delta$ in seconds, which we adopt, together with its constant, from PRAGMA~\cite{ostroukhov2026pragma}.
Since rotary embeddings make the attention score between two payments $i$ and $j$ depend on the difference of their positions, $\phi(\delta_i) - \phi(\delta_j) = 8 \ln\left((8 + \delta_i) / (8 + \delta_j)\right)$, the model perceives the log-ratio of their elapsed times rather than their distance in the sequence.
The same gap therefore counts more between recent payments than between old ones: the logarithm preserves the resolution between recent payments, where the difference between 10 seconds and 2 minutes matters, while compressing long gaps, where the difference between 400 and 402 days does not.

\paragraph{Hyperparameters}
\cref{tab:architecture} lists the default hyperparameters of Chopper.
The feed-forward hidden dimension is set to $\frac{8}{3} d$ rather than the usual $4d$, since a gated feed-forward network uses three weight matrices instead of two, which keeps the number of parameters and operations equal to those of a standard feed-forward network with hidden dimension $4d$.
With 3 heads, the head dimension is 64, a head size supported by fused attention kernels such as FlashAttention~\cite{dao2022flashattention}.
The resulting model is compact, with approximately 6.2M parameters, most of which lie in the encoder.

\begin{table}[htp]
\caption{Default hyperparameters of Chopper.}
\label{tab:architecture}
\centering
\footnotesize
\begin{tabular}{ll}
\shline
Hyperparameter & Value \\
\hline
Layers $N$ & 12 (6 feature, 6 time) \\
Hidden dimension $d$ & 192 \\
Attention heads & 3 (head dimension 64) \\
Summary tokens per payment $K$ & 4 \\
Feed-forward activation & SwiGLU \\
Feed-forward hidden dimension & 512 ($\frac{8}{3} d$) \\
Maximum sequence length $L$ & 512 (256 historical, 256 recent) \\
Rank cap $R$ & 32 \\
Dropout & 0.1 \\
\hline
Parameters & $\approx$6.2M \\
\quad of which encoder & $\approx$5.3M \\
\quad of which embedding & $\approx$0.9M \\
\shline
\end{tabular}
\end{table}

\subsection{Masked Pre-training}
\label{sec:pretraining}
In the first training stage, Chopper is pre-trained to reconstruct masked tokens of the payment grid.
The pre-training corpus is built with the same sequence construction as the fine-tuning data, from a random sample of payments used as scored payments, i.e., as the last payment of each sequence.

\paragraph{Patch masking}
Masking isolated cells, as in BERT~\cite{devlin2019bert}, can largely be solved on the payment grid through two shortcuts.
First, many attributes, such as currency barely change within a merchant, so a masked cell can be copied from the payment above it.
Second, derived attributes are deterministic functions of other attributes of the same payment, so a masked cell can be recomputed from its neighbors in the same row.
Chopper therefore masks \textit{patches}, each defined by a set of attributes and a window of consecutive payments, so that the cells that would reveal the answer are masked together with it; \cref{tab:ablation_masking} shows that this is the design choice of Chopper with the largest impact on recall and pROC-AUC.
Each sequence receives many patches, and the masked cells are their union.
Each patch independently draws one of four modes that determine its set of attributes:
1) \textit{cell}, a single attribute at a single payment;
2) \textit{column span}, a single attribute over a window of payments, which removes the first shortcut;
3) \textit{group span}, a group of related attributes over a window of payments, which also removes the second shortcut; and
4) \textit{event}, all attributes over a window of payments, which asks the model which payments took place at all.
Window lengths follow a truncated geometric distribution, as in SpanBERT~\cite{joshi2020spanbert}, $\min(\mathrm{Geom}(0.2), 24)$, where SpanBERT clips span lengths at 10 instead, with a cap of 4 payments for the event mode.
The modes are drawn with probabilities 0.1, 0.2, 0.5, and 0.2, respectively.
We set these values heuristically and did not tune them.
Group span receives half of the patches, since it is the mode that removes both shortcuts while leaving the other attributes of the masked payments visible.
Since patches of different modes cover very different numbers of cells, these probabilities differ from the share of the objective each mode receives: ignoring overlaps, the cell, column span, group span, and event modes contribute approximately 0.5\%, 3.5\%, 25\%, and 71\% of the masked cells, respectively.
The event mode therefore already dominates the objective at a probability of 0.2, which is why its probability is kept low and its windows are capped at 4 payments, while the cell and column span modes take up only a small fraction of the masking budget.

Attribute groups are defined by derivability: two attributes belong to the same group if one can be computed from the other, e.g., an amount, its currency, and its converted amount.
Each patch targets one group, and the groups are not equally likely to be chosen.
If they were, groups whose patches cover many cells, such as the timestamp attributes masked over the whole sequence, would dominate the objective.
Instead, the probability of choosing a group is inversely proportional to the average number of payments its patch spans.
As a result, each group receives a share of the masked cells proportional to its number of attributes, i.e., to its share of the grid.
A per-group weight can further scale this share; it is 1 for all groups except the fraud label, whose weight is 4.

The number of patches per sequence is set so that together they mask a target fraction $\rho = 0.15$ of the maskable cells.
Since patches can overlap, dividing the target by the size of a patch would mask too few cells.
If each patch covers on average a fraction $f$ of the cells and patches were independent, $n$ patches would leave a fraction $(1 - f)^n$ of the cells unmasked.
Setting $(1 - f)^n = 1 - \rho$ and solving for $n$ gives
\begin{equation}
    n = \left\lceil \frac{\log(1 - \rho)}{\log(1 - f)} \cdot \gamma \right\rfloor,
\end{equation}
\noindent where $\lceil \cdot \rfloor$ denotes rounding.
In practice, patches overlap more than independent ones would, since they target the same groups and cluster around repeated values, so the factor $\gamma = 1.1$ adds 10\% more patches to reach the target.
Of the masked cells, 90\% are replaced by a mask token and 10\% keep their original token but are still predicted.
Unlike BERT, we do not replace masked cells with random tokens.
Attributes that define the structure of the sequence, i.e., the time before the scored payment, the block a payment belongs to, and whether it was paid before the scored payment, are never masked, and attributes that are functions of the timestamp, such as the day of the week, are masked over the whole sequence or not at all.
Rank tokens are computed before masking, so a surviving \texttt{rank1} token implies that another occurrence of the same value lies inside a masked window.
Since most identity cells are \texttt{unique}, the centers of patches that cover identity attributes are biased towards payments carrying a repeated value, which are sampled with a nine times larger weight.

\paragraph{Output head and loss}
Since the encoder ends with a time layer that updates only the summary tokens, a head reading only the masked cell would leave the last layer without gradient.
The prediction for a masked cell $(t, a)$ therefore combines the final representation of the cell $\mathbf{c}_{t,a}$, the concatenated summary tokens of its payment $\mathbf{u}_t \in \mathbb{R}^{Kd}$, and the merchant vector:
\begin{equation}
    \mathbf{g}_{t,a} = \mathrm{LN}\left(\mathrm{GELU}\left(\mathbf{W}_c \mathbf{c}_{t,a} + \mathbf{W}_u \mathbf{u}_t + \mathbf{W}_m \mathbf{m} + \mathbf{b}\right)\right).
\end{equation}
\noindent The logits are computed against the tied embedding matrix~\cite{press2017using}, restricted to the tokens $V_a$ of attribute $a$, i.e., $\ell_{t,a}(v) = \mathbf{g}_{t,a} \cdot \mathbf{E}[v] + \beta_v$ for $v \in V_a$, where $\beta_v$ is a learned bias.
The loss is the weighted cross-entropy over the set $\mathcal{M}$ of masked cells:
\begin{equation}
\label{eq:mlm}
    \mathcal{L}_\text{MLM} = - \frac{1}{\sum_{\mathcal{M}} w_{t,a}} \sum_{(t,a) \in \mathcal{M}} w_{t,a} \log \frac{e^{\ell_{t,a}(x_{t,a})}}{\sum_{v \in V_a} e^{\ell_{t,a}(v)}}.
\end{equation}
Restricting the softmax to $V_a$ is not only cheaper than a softmax over the full vocabulary, it is also the correct objective, since the column of a cell already determines its attribute.
The weight $w_{t,a}$ is 1 for all cells except the \texttt{unique} and \texttt{NULL} tokens of identity attributes, which make up the vast majority of their cells and are weighted by 0.15, so that the objective focuses on the few cells whose values repeat within the sequence.

\paragraph{Interplay with the architecture}
The masked objective and the alternating architecture reinforce each other.
Since patch masking removes the cells of the same payment that would reveal a masked value, the most informative evidence for predicting it lies in the other payments of the sequence, e.g., the values the same attribute takes at neighboring payments.
In Chopper, however, the cells of different payments never attend to each other directly: information can cross payments only through the summary tokens in the time layers.
Hence, to reconstruct a masked cell, the evidence from other payments must first be written into their summary tokens by the feature layers, carried across the sequence by the time layers, and read back by the masked cell in the next feature layer, as illustrated in \cref{fig:attention}(c).
Pre-training thus encourages the summary tokens to encode a rich representation of the content of each payment and of its relation to the rest of the sequence, which is precisely the representation that the fraud detection head reads during fine-tuning.

\subsection{Fine-tuning}
\label{sec:finetuning}
In the second stage, the embedding and the encoder are initialized from the pre-trained model, the output head of the pre-training stage is discarded, and all parameters are fine-tuned for fraud detection.
The classification head reads the $K$ summary tokens of the scored payment, which is the last payment of the sequence and has therefore gathered information from all other payments through the time layers.
They are concatenated into $\mathbf{u}_T \in \mathbb{R}^{Kd}$ and mapped to a fraud score by a linear layer, $\hat{y} = \sigma(\mathbf{w}^\top \mathbf{u}_T + b)$, with dropout applied to $\mathbf{u}_T$.
The model is trained with the binary cross-entropy loss
\begin{equation}
    \mathcal{L}_\text{BCE} = - y \log \hat{y} - (1 - y) \log (1 - \hat{y}).
\end{equation}
\section{Experiments}
In this section, we first present the datasets, the evaluation protocol, and the baselines in \cref{sec:setup}.
Next, in \cref{sec:main_exp}, we compare Chopper with a gradient-boosted tree baseline whose engineered features are computed over the same payment sequences.
Finally, in \cref{sec:ablation}, we present an ablation study of the masking strategy, the tokenization of identity attributes, and the construction of the input sequences.

\subsection{Dataset and Experiment Setup}
\label{sec:setup}

\paragraph{Datasets}
The datasets are built from card payments processed by Mollie between February 2024 and July 2026, and they are split by the month of the scored payment into three disjoint periods.
Scored payments are drawn from paid card payments, since a fraud label, i.e., a fraud report filed after the payment, is only defined for them.
The training set covers February 2024 to May 2026; legitimate payments are undersampled yielding approximately 1M sequences.
The validation set covers June 2026; it keeps all fraudulent payments of the month and undersamples legitimate ones to the ratio of the training set, which yields approximately 30k sequences.
The out-of-time (OOT) test set covers July 2026 and is not sampled at all: it contains all eligible card payments of the month.
The validation month separates the training and the test period, so the test set is never adjacent to a month seen during training.

The pre-training corpus is built from a random sample of the payments of the training period, with a cap on the number of scored payments per merchant and month, since two sequences of the same merchant scored an hour apart are nearly identical.
Unlike the fine-tuning data, it is split by merchant rather than by month: approximately 6M sequences are used for training and approximately 150k sequences from held-out merchants for evaluating the masked objective.
The corpus ends at the start of the validation month, so neither the validation nor the test period is seen during pre-training.

\paragraph{Metrics}
A fraud detection model operates at a fixed, low false positive rate (FPR), since every flagged legitimate payment imposes friction on a genuine customer.
We report the area under the precision-recall curve (PR-AUC), which is computed at the true prevalence of the test set and is therefore dominated by the precision of the highest-ranked payments.
We also report the recall at 1\% FPR, which is the fraction of fraudulent payments blocked at that operating point, and the partial ROC-AUC up to 1\% FPR, standardized as in~\cite{mcclish1989analyzing} (pROC-AUC).
We report every metric as the relative improvement (RI) over the GBDT baseline described below, e.g., an RI of +10\% denotes a metric 10\% higher than that of the baseline. This is because absolute metrics are commercially sensitive.
Standard deviations are expressed in percentage points of RI.
Results of Chopper in its default configuration are reported as the mean and standard deviation over five random seeds; the GBDT baseline and the ablations of \cref{sec:ablation} come from a single run.
Since fraud keeps being reported for weeks after a payment, all models are evaluated on the fraud labels known two months after the end of the test month.

\paragraph{Training}
Both stages use AdamW~\cite{loshchilov2019decoupled} with a weight decay of 0.01, a linear warm-up over the first 5\% of the steps, and a cosine decay to zero~\cite{loshchilov2017sgdr}, and each stage runs for one epoch.
The peak learning rate is $10^{-3}$ for pre-training and $3 \times 10^{-4}$ for fine-tuning.
Since sequence lengths vary widely across merchants, batches are formed dynamically: sequences are sorted by length and packed up to a budget of 640k padded tokens and at most 256 sequences per batch, and gradients are accumulated over 5 batches per optimizer step.
Training runs in bfloat16 mixed precision on a single NVIDIA A100 80GB GPU, and takes approximately 14 hours for pre-training and 3 hours for fine-tuning.
The validation set is scored 20 times during fine-tuning to monitor training, but no checkpoint is selected on it; instead, the final model is the uniform average of the weights of the last five checkpoints~\cite{vaswani2017attention}, a form of weight averaging~\cite{izmailov2018averaging}.
Each fine-tuning run starts from the pre-trained model of the same seed.

\paragraph{Baselines}
The baseline is a gradient-boosted decision tree (GBDT) classifier, implemented with LightGBM~\cite{ke2017lightgbm}.
Since Chopper observes up to 512 payments of the merchant, a gain over a tree model restricted to the scored payment and to daily merchant aggregates could stem from the additional context rather than from the model.
The baseline therefore observes the same context through engineered features.
Its candidate features comprise 39 features that describe the scored payment, and the merchant through aggregates computed on a daily basis, together with more than 300 context features that aggregate the same sequence that Chopper reads, with the same blocks and the same rules for which fraud labels and outcomes are visible.
The context features cover four families:
1) \textit{velocity}, i.e., counts, declines, and amounts over horizons from one hour to the whole block;
2) \textit{identity repetition}, i.e., for each identity attribute, the number of distinct values and the number of payments sharing the value of the scored payment, the tabular counterpart of rank tokenization;
3) \textit{cross-identity fan-out}, e.g., the number of distinct cardholders on the IP address or the exact amount of the scored payment; and
4) \textit{fraud history}, i.e., the number and recency of known frauds of the merchant, and whether an identity of the scored payment appears on one of them.
Its features are selected among these candidates and its hyperparameters tuned by cross-validation over the training period, and it is trained with the same training period, labels, and undersampling rules as Chopper.

\subsection{Comparison with a Gradient-Boosted Tree Baseline}
\label{sec:main_exp}
\cref{tab:main} compares Chopper with the GBDT baseline.

\begin{table}[htp]
\caption{
Fraud detection performance on the out-of-time month.
Each metric is reported as the relative improvement over the GBDT baseline, in percent.
All metrics are computed at the true prevalence, and recall and pROC-AUC are read at 1\% false positive rate (FPR).
The Chopper row reports the mean and standard deviation over five random seeds.
Bold values indicate the best results.
}
\label{tab:main}
\centering
\footnotesize
\setlength{\tabcolsep}{4pt}
\begin{tabular}{lccc}
\shline
Model & PR-AUC & Recall & pROC-AUC \\
\hline
GBDT baseline & -- & -- & -- \\
\hline
\textbf{Chopper} & \textbf{+105.2} {\scriptsize $\pm$ 8.4} & \textbf{+27.2} {\scriptsize $\pm$ 1.1} & \textbf{+11.7} {\scriptsize $\pm$ 0.3} \\
\shline
\end{tabular}
\end{table}

Chopper improves over the baseline by 105\% in PR-AUC, 27\% in recall, and 12\% in pROC-AUC.
Since both models observe the same payment sequences, this gain is not explained by a longer context: the patterns that Chopper learns from the raw sequence are not recovered by engineered aggregates of the same data.
The largest relative improvement is in PR-AUC, i.e., in the precision of the highest-ranked payments.

\subsection{Ablation Study}
\label{sec:ablation}
To measure the contribution of the main design choices of Chopper, we train variants that each replace a single component of the default configuration: the masking strategy, the tokenization of identity attributes, and the construction of the input sequences.
Each variant is pre-trained and fine-tuned from scratch with the same data, hyperparameters, and seed as one of the five runs of the default configuration.
Since the variants are single runs, we read their differences against the seed-to-seed standard deviation of the default configuration, which is reported in each table.

\paragraph{Patch masking}
The \textit{random masking} variant pre-trains with classic masking of isolated cells, i.e., with the cell mode of \cref{sec:pretraining} only, and with the same masking ratio as the default configuration.
The results are presented in \cref{tab:ablation_masking}.

\begin{table}[htp]
\caption{
Ablation of the masking strategy on the out-of-time month.
Metrics are reported as the relative improvement over the GBDT baseline in percent; the default configuration reports the mean and standard deviation over five seeds, and the variant is a single run.
Bold values indicate the best result per column.
}
\label{tab:ablation_masking}
\centering
\footnotesize
\setlength{\tabcolsep}{4pt}
\begin{tabular}{lccc}
\shline
Variant & PR-AUC & Recall & pROC-AUC \\
\hline
Chopper (default) & \textbf{+105.2} {\scriptsize $\pm$ 8.4} & \textbf{+27.2} {\scriptsize $\pm$ 1.1} & \textbf{+11.7} {\scriptsize $\pm$ 0.3} \\
\hline
Random masking & +65.6 & +15.9 & +7.3 \\
\shline
\end{tabular}
\end{table}

Replacing patch masking with random masking causes the largest drop of all variants at the operating point: the RI in recall falls from +27.2\% to +15.9\%, and the RI in pROC-AUC from +11.7\% to +7.3\%, i.e., by more than 14 standard deviations.
This is consistent with the analysis of \cref{sec:pretraining}: when isolated cells are masked, most of them can be copied from the payment above or recomputed from the other attributes of the same payment, so pre-training does not force the summary tokens to carry information across payments, which is the representation that fine-tuning relies on.

\paragraph{Rank tokenization}
The \textit{hash tokenization} variant replaces the rank tokenization of identity attributes with a common way of embedding high-cardinality identifiers: the hashing trick~\cite{weinberger2009feature} with multiple hash functions~\cite{svenstrup2017hash}, whose embeddings are combined by an elementwise product~\cite{shi2020compositional}.
Each identity value is mapped by two hash functions, salted per attribute, to two of 4096 buckets, and it is embedded as the elementwise product of the corresponding rows of a table of $8192 \times d$ learned embeddings shared by all identity attributes.
Two values of a sequence thus share an embedding only if they collide under both functions, which occurs for less than one pair in a hundred sequences of 512 distinct values.
In pre-training, a masked identity cell is predicted as its two bucket indices.
The masked cells and their loss weights are the same as in the default configuration, and the additional embedding table increases the number of parameters from 6.2M to 7.8M.
The results are presented in \cref{tab:ablation_tokenization}.

\begin{table}[htp]
\caption{
Ablation of the tokenization of identity attributes on the out-of-time month.
Metrics are reported as the relative improvement over the GBDT baseline in percent; the default configuration reports the mean and standard deviation over five seeds, and the variant is a single run.
Bold values indicate the best result per column.
}
\label{tab:ablation_tokenization}
\centering
\footnotesize
\setlength{\tabcolsep}{4pt}
\begin{tabular}{lccc}
\shline
Variant & PR-AUC & Recall & pROC-AUC \\
\hline
Chopper (default) & \textbf{+105.2} {\scriptsize $\pm$ 8.4} & \textbf{+27.2} {\scriptsize $\pm$ 1.1} & \textbf{+11.7} {\scriptsize $\pm$ 0.3} \\
\hline
Hash tokenization & +61.6 & +19.8 & +8.2 \\
\shline
\end{tabular}
\end{table}

The hash tokenization reduces the RI in PR-AUC from +105.2\% to +61.6\% and in pROC-AUC from +11.7\% to +8.2\%, despite 25\% more parameters.
Both tokenizations preserve the identity of a value almost exactly, but they differ in how repetition reaches the model.
With hashing, the model must detect that two payments share a value by comparing their embeddings through attention, and the embedding of a value that occurs in a handful of sequences is rarely trained.
With rank tokenization, repetition is resolved before the first layer and expressed by a small set of tokens whose meaning is the same in every sequence, so the model can use it directly.

\paragraph{Sequence construction}
We compare the default construction with two alternatives:
1) a \textit{time-capped recent block}, which keeps the 256 slots of the recent block but restricts them to payments created at most 14 days before the scored payment, so that the block covers the same time span at every merchant; and
2) \textit{no historical block}, which fills all 512 slots with recent payments, again restricted to the last 14 days; since payments this recent almost never carry a fraud label, the fraud label attribute is removed from this variant.
The results are presented in \cref{tab:ablation_context}.

\begin{table}[htp]
\caption{
Ablation of the sequence construction on the out-of-time month.
Metrics are reported as the relative improvement over the GBDT baseline in percent; the default configuration reports the mean and standard deviation over five seeds, and the variants are single runs.
Bold values indicate the best result per column.
}
\label{tab:ablation_context}
\centering
\footnotesize
\setlength{\tabcolsep}{4pt}
\begin{tabular}{lccc}
\shline
Variant & PR-AUC & Recall & pROC-AUC \\
\hline
Chopper (default) & +105.2 {\scriptsize $\pm$ 8.4} & \textbf{+27.2} {\scriptsize $\pm$ 1.1} & \textbf{+11.7} {\scriptsize $\pm$ 0.3} \\
\hline
Time-capped recent block & \textbf{+115.0} & +23.8 & +10.7 \\
No historical block & +91.3 & +21.5 & +9.7 \\
\shline
\end{tabular}
\end{table}

Both alternative constructions perform worse than the default one at the operating point.
Restricting the recent block to the last 14 days reduces the RI in recall by 3.3 percentage points and in pROC-AUC by 1.0, i.e., by about three standard deviations each, while its PR-AUC lies within two standard deviations of the default configuration.
Defining the recent block by a number of payments rather than a time span thus works better, since at a merchant with few payments a 14-day window contains little or no context.
Removing the historical block in favor of a longer recent block is more harmful, with a drop of 5.7 percentage points in recall and 2.0 in pROC-AUC, although the recent block doubles in size.
Since this variant also restricts the recent block to the last 14 days, the effect of the historical block alone is isolated by comparing it with the time-capped variant, which shares that restriction: replacing the 256 historical slots with 256 additional recent payments reduces the RI by a further 23.7 percentage points in PR-AUC, 2.3 in recall, and 1.0 in pROC-AUC.
The settled, fraud-enriched history of the merchant therefore carries information that additional recent payments do not provide, which supports the two-block construction of \cref{sec:problem}.
\section{Limitations and Future Work}
\label{sec:limitations}
The ablations are single runs, and repeating them over multiple seeds would sharpen the comparison between design choices.
Some hyperparameters were also set heuristically and not studied: the probabilities of the masking modes, and the even split of the context window between the recent and the historical block.
Similarly, we did not experiment with removing dropout.
Each stage of Chopper runs for a single epoch, a regime in which language models pre-trained without dropout match or exceed the downstream performance of those trained with it~\cite{liu2025drop}.
Dropout also reduces the number of gradient updates that each parameter receives without a matching reduction in step time, so removing it makes better use of a fixed compute budget~\cite{geiping2023cramming}, which could shorten training at no cost in accuracy.

The selection of the payments that fill the context window could also be revisited, since the window covers very different time spans across merchants: the recent block of a large merchant spans a few hours, whereas that of a small merchant can span years.
Alternatives include randomly sampling the payments of large merchants over a longer period, or selecting the payments most related to the scored payment, e.g., those that share an identity attribute with it.

Beyond these limitations, Chopper is evaluated here as a standalone model, whereas its representation of the merchant's traffic could also be combined with engineered features, e.g., as input to a tree model.
Merchant-level payment sequences may also support tasks beyond fraud detection, such as merchant risk assessment or chargeback prediction; the same approach could be applied to them by adapting the attributes and labels shown in the sequence to the target task.
\section{Conclusion}
In this paper, we presented Chopper, a transformer-based model that is pre-trained on merchant-level payment sequences and fine-tuned for credit card fraud detection.
Its backbone adapts established techniques to payment data: it alternates feature attention within a payment with time attention across payments, restricted to a small set of summary tokens per payment, and it is pre-trained by masking rectangular patches of the payment grid before being fine-tuned on scarce fraud labels.
On top of this backbone, Chopper introduces two components tailored to merchant-level payment sequences: a rank tokenization that exposes the repetition of high-cardinality identity attributes within the sequence, and a sequence construction that pairs the merchant's most recent payments with a fraud-enriched historical block under strict label visibility rules.

On an out-of-time month of approximately 5M card payments, Chopper outperforms a gradient-boosted tree baseline by 105\% in PR-AUC, and by 27\% in recall and 12\% in partial ROC-AUC at 1\% false positive rate, averaged over five random seeds.
Since the baseline observes the same payment sequences through more than 300 engineered context features, this gain stems from the model rather than from the longer context it observes.
The ablation study further shows that each of the main design choices contributes to this result: at the operating point, patch masking is the most important one, followed by rank tokenization and the historical block, while in PR-AUC rank tokenization has the largest effect.

\bibliographystyle{ACM-Reference-Format}
\bibliography{reference}

\end{document}